\documentclass[10pt,twocolumn,letterpaper]{article}
\usepackage[pagenumbers]{cvpr}
\usepackage[letterpaper,margin=1in]{geometry}
\usepackage{times}
\usepackage{graphicx}
\usepackage[table]{xcolor}
\usepackage{amsmath,amssymb,bm}
\usepackage{booktabs,tabularx,array,multirow}
\usepackage{microtype}
\usepackage{placeins}
\usepackage{needspace}
\usepackage{float}
\usepackage{url}
\definecolor{cvprblue}{rgb}{0.21,0.49,0.74}
\usepackage[pagebackref,breaklinks,colorlinks,allcolors=cvprblue]{hyperref}
\hypersetup{pdftitle={DriftRect: Selective Trajectory Rectification for Faithful Flow-Based Image Editing},
    pdfauthor={Xiaotian Zheng, Zhenbo Yu, Jimin Dai, Lei Luo}}
\graphicspath{{figures/}}
\newcommand{\method}{\textsc{DriftRect}}
\newcommand{\flowedit}{FlowEdit}
\newcommand{\bwr}{\textsc{BWR}}
\newcommand{\serial}{\textsc{FS}}

\title{DriftRect: Selective Trajectory Rectification for \\
	Faithful Flow-Based Image Editing}

\author{Xiaotian Zheng \quad Zhenbo Yu \quad Jimin Dai \quad Lei Luo\textsuperscript{*}\\[3pt]
	Nanjing University of Science and Technology\\[2pt]
	\small \textsuperscript{*}Corresponding author.}
\begin{document}
	\maketitle

	\begin{abstract}
		Text-guided image editing aims to follow target instructions while preserving unrelated source content. Inversion-free methods enable direct editing but may introduce unwanted changes, whereas inversion-based methods can better preserve source structure at the cost of editing flexibility. We propose DriftRect, a selective trajectory rectification framework that combines the strengths of both approaches. DriftRect retains the native source--target velocity difference as its editing drive and uses source inversion to provide auxiliary references. By comparing source and target-conditioned responses, we identify where changes should be encouraged and where the source should be protected. Exterior velocity damping and bounded source-reference corrections reduce unwanted drift, while channel--time release and changed-token compensation support the intended edits. We also introduce Block-wise Weight Reuse (BWR) to reduce repeated model-weight transfers during editing. Experiments on Controlled28 and PIE-Bench show improved source preservation. On PIE-Bench, DriftRect reduces LPIPS-I and background LPIPS by 2.46\% and 3.02\% compared with FlowEdit. Under 4-GiB weight streaming, BWR speeds up cached execution of the same controller by $1.741\times$ while preserving the tested BF16 outputs.
	\end{abstract}

	\section{Introduction}
	\label{sec:intro}
	
\begin{figure}[t]
		\centering
		\includegraphics[width=\linewidth]{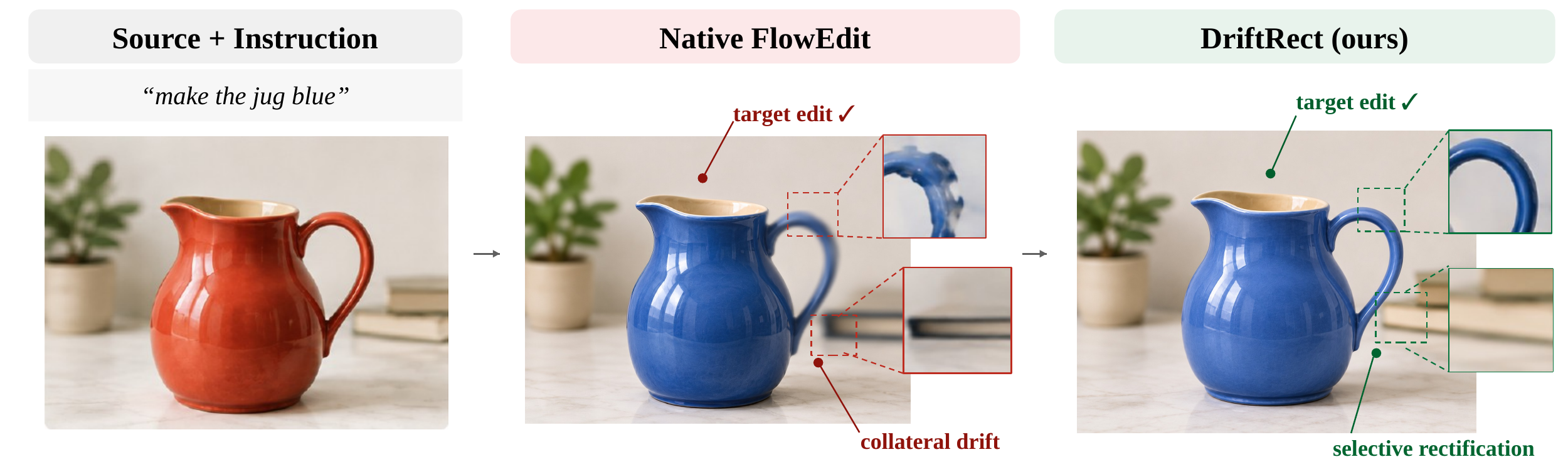}
		\caption{Motivation of \method{}. Both methods achieve the requested color edit, but native \flowedit{} introduces collateral changes to the jug handle and background. \method{} selectively suppresses these unintended changes while preserving the target edit.}
		\label{fig:motivation}
	\end{figure}

	Recent advances in diffusion and flow-based generative models have enabled text-guided image editing across objects, attributes, and scenes. Existing approaches can be broadly categorized into inversion-free direct editing and inversion-based editing, depending on how source-image information is incorporated. Among inversion-free approaches, FlowEdit~\cite{kulikov2025flowedit} constructs an editing trajectory from the difference between velocities conditioned on the source and target prompts in a pretrained flow model, avoiding per-image inversion. However, the spatial support of this velocity difference is not explicitly constrained by the requested edit. Even when an instruction concerns a local attribute, the induced motion may extend to unrelated regions and accumulate into visible structural or appearance drift over multiple updates. As illustrated in Fig.~\ref{fig:motivation}, FlowEdit successfully changes the jug to blue but also introduces unintended changes to the handle and background details.
	
	Inversion-based editing methods recover source-consistent latent states or trajectories, providing image-specific references for preserving instance structure and appearance~\cite{song2021ddim,mokady2023nulltext,rout2025semantic}. These references primarily support reconstruction of the original image. When reconstruction-oriented trajectories or constraints are imposed too strongly on the editing dynamics, the resulting updates may favor the original attributes and restrict the semantic changes required by the target instruction. Therefore, these two editing paradigms reveal complementary challenges: direct editing requires spatial control over unintended motion, while inversion-based editing requires careful regulation of how source-reconstruction information influences the target edit.
	
	To preserve regions unrelated to the requested edit while maintaining effective target editing, we propose \method{}, a selective trajectory rectification framework. We retain the native source--target velocity difference as the editing drive while using source inversion as auxiliary reference information. Comparing responses conditioned on the source and target prompts at a shared probe state reveals where the requested change should be encouraged and where the source should remain protected. Exterior damping suppresses unwanted motion, and a bounded pullback toward an aligned source state addresses accumulated drift. Within the edit support, channel--time release and changed-token compensation allow the target edit to develop. All four corrections act along the same native-driven editing trajectory instead of replacing it with a reconstruction path.
	
	Selective rectification requires multiple conditional model evaluations at each active editing step. Under limited GPU memory, executing these paths through separate transformer traversals repeatedly transfers the same model weights between host and device. To avoid redundant transfers, we introduce \bwr{}, a block-wise weight-residency reuse strategy for output-equivalent execution. Rather than merging conditional paths into a larger batch or reducing model evaluations, \bwr{} independently executes the existing paths while each transformer block remains resident in GPU memory. This schedule reduces redundant parameter transfers while preserving the original batch-one operations, intermediate numerical behavior, and solver updates under the tested execution conditions.
	
	Our experiments on Controlled28 and PIE-Bench demonstrate the effectiveness of \method{} in improving source preservation. On PIE-Bench, \method{} reduces LPIPS-I, BG-LPIPS, and Boundary-MSE by 2.46\%, 3.02\%, and 2.94\% compared with \flowedit{}, and the component study identifies spatial support and channel--time release as the clearest preservation contributors. Among 514 paired outputs jointly judged completed by the frozen automated evaluator, all three reported preservation distances favor \method{}. Under 4-GiB weight streaming, \bwr{} accelerates cached execution of the same full controller by 1.741$\times$, retaining the tested BF16 outputs.
	
	\noindent Our contributions are threefold.
	\begin{itemize}\setlength{\itemsep}{0pt}\setlength{\topsep}{2pt}
		\item We introduce exterior velocity damping and inversion-referenced source pullback to reduce unwanted drift and improve preservation of non-edit regions.
		\item We introduce inversion-conditioned channel--time release and changed-token compensation to improve target editability while retaining the native editing drive.
		\item We introduce Block-wise Weight Reuse to reduce redundant weight transfers and accelerate output-equivalent execution under limited GPU memory.
	\end{itemize}
	\begin{figure*}[!t]
		\centering
		\includegraphics[width=.86\textwidth]{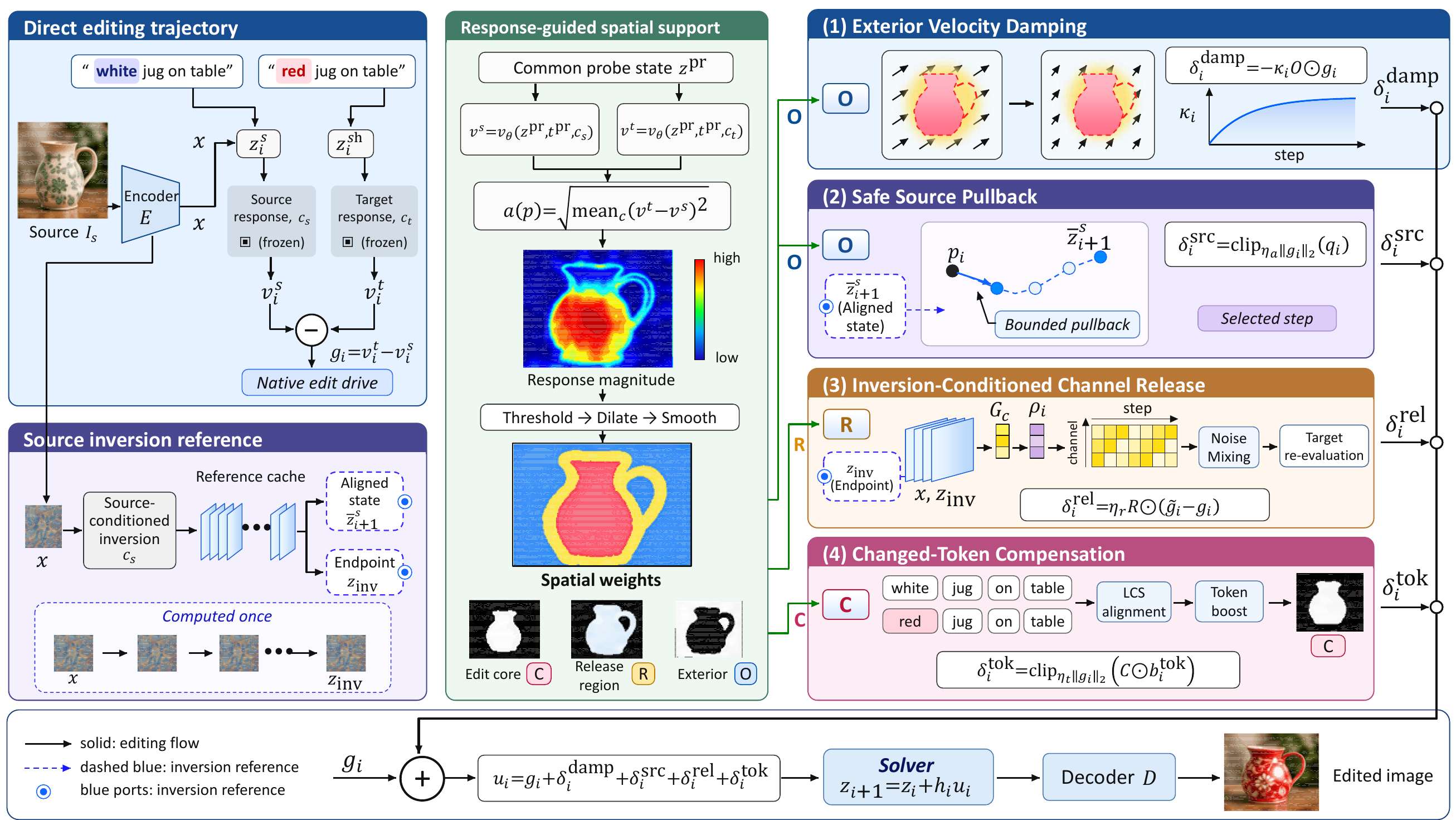}
		\caption{Overall framework of \method{}. Native \flowedit{} supplies the editing drive. Prompt-response support guides the four corrections; source inversion supplies an endpoint for channel--time release and an aligned state for source pullback. The edit core $C$, release region $R$, and exterior weight $O$ are functional spatial supports that may overlap.}
		\label{fig:overview}
	\end{figure*}
	
	\section{Related Work}
	\label{sec:related}
	\paragraph{Editing trajectories and source preservation.}
	Text-guided editing builds on latent diffusion~\cite{rombach2022ldm} and explores noise perturbation~\cite{meng2022sdedit}, source inversion~\cite{song2021ddim,mokady2023nulltext,kim2022diffusionclip}, and edit-friendly or stochastic inversion~\cite{huberman2024editfriendly,kang2024eta,ju2024pnp,rout2025semantic}. Other diffusion editors use attention, masks, instruction tuning, or image-specific adaptation~\cite{hertz2023prompt,couairon2023diffedit,brooks2023instructpix2pix,kawar2023imagic}. In flow-based editing, \flowedit{} and FlowAlign operate on transport trajectories~\cite{kulikov2025flowedit,kim2026flowalign}, while RF-Edit, FireFlow, DNAEdit, and DirectEdit investigate inversion and source--target noise or feature interfaces~\cite{wang2025rfedit,deng2025fireflow,xie2025dnaedit,yang2026directedit}. Source-aware flow methods also study trajectory alignment and velocity compensation~\cite{xu2025unveil,dao2026steerflow}. FlowDC decomposes complex instructions and decays velocity components orthogonal to an editing-direction subspace~\cite{jiang2026flowdc}; our method instead keeps the FlowEdit drive intact and allocates local residual corrections using prompt-response support. Stable Flow, ReFlex, and KV-Edit reuse attention or key--value information~\cite{avrahami2025stable,kim2025reflex,zhu2025kvedit}, building on feature and mutual-attention reuse~\cite{tumanyan2023pnpfeatures,cao2023masactrl}. ReFlex adapts attention using mid-step source features. DecFlowEdit decouples localization and edit guidance~\cite{zhan2026decflowedit}, while Constrained Edit Fields decomposes edit fields to allocate spatial responsibility~\cite{kang2026cef}. In contrast, \method{} estimates support from source/target responses at a shared probe state and adds localized residuals to FlowEdit's original velocity difference.
	
	\paragraph{Numerically faithful execution.}
	Heterogeneous-memory systems such as FlexGen expose the cost of streamed model weights~\cite{sheng2023flexgen}, while FireFlow reduces numerical work through its inversion solver~\cite{deng2025fireflow}. \bwr{} instead reduces redundant weight transfers without removing editing evaluations: it reuses each streamed transformer block across independent batch-one paths, preserving the tested BF16 operation and rounding order. The savings arise from reusing resident weights rather than eliminating conditional evaluations.
	
	\section{Method}
	\label{sec:method}
	
	\method{} keeps the native source--target velocity difference as the editing actuator and applies spatially controlled corrections, with norm bounds on selected residuals. This correction controller serves two complementary functions: exterior preservation (damping and source pullback) and edit-support release (channel--time modulation and changed-token compensation).
	
	\subsection{Native Editing and Source Reference}
	\label{subsec:driftrect_paths}
	Let $I_s$ be the source image, $c_s$ the source prompt, $c_t$ the target prompt, $\mathbf x=E(I_s)$ its latent, and $\mathbf v_\theta(\mathbf z,t,c)$ the frozen flow velocity with guidance absorbed. Following \flowedit{}, at active step $i$ we construct
	\begin{align}
		\mathbf z_i^s&=(1-\sigma_i)\mathbf x+\sigma_i\bm\epsilon_i,\label{eq:driftrect-source}\\
		\mathbf z_i^{\mathrm{sh}}&=\mathbf z_i+\mathbf z_i^s-\mathbf x,\label{eq:driftrect-shift}\\
		\mathbf g_i&=\mathbf v_\theta(\mathbf z_i^{\mathrm{sh}},t_i,c_t)
		-\mathbf v_\theta(\mathbf z_i^s,t_i,c_s).\label{eq:drive}
	\end{align}
	An independent fixed source-inversion adapter provides an endpoint $\mathbf z_{\mathrm{inv}}$ and solver-aligned reference states $\bar{\mathcal T}_s=\{\bar{\mathbf z}_i^s\}_i$. Unlike the sampled $\mathbf z_i^s$ used to calculate $\mathbf g_i$, these states encode source-specific reference information. The controller uses the endpoint for channel selection and one aligned state for source pullback, not the entire reconstruction trajectory as the editing path.
	
	With $\mathbf z_0=\mathbf x$ and $h_i=\sigma_{i+1}-\sigma_i$, its update is
	\begin{align}
		\mathbf u_i&=\mathbf g_i+\bm\delta_i^{\mathrm{damp}}
		+\bm\delta_i^{\mathrm{src}}+\bm\delta_i^{\mathrm{rel}}
		+\bm\delta_i^{\mathrm{tok}},\label{eq:driftrect-controller}\\
		\mathbf z_{i+1}&=\mathbf z_i+h_i\mathbf u_i.\label{eq:update}
	\end{align}
	The preserve--release terms serve different functions but may act on overlapping supports. Setting all residuals to zero recovers the native update exactly.
	
	\subsection{Response-Guided Edit Support}
	\label{subsec:driftrect_support}
	To localize prompt-responsive motion, we compare source and target velocities at the same probe state $\mathbf z^{\mathrm{pr}}$ and time $t^{\mathrm{pr}}$ in the first active step. For position $p$, with $\mathbf v^{s/t}=\mathbf v_\theta(\mathbf z^{\mathrm{pr}},t^{\mathrm{pr}},c_{s/t})$, define
	\begin{equation}
		a(p)=\sqrt{\operatorname{mean}_{c}\bigl[(v^t_{p,c}-v^s_{p,c})^2\bigr]}.\label{eq:response}
	\end{equation}
	Thresholding at quantile $q$, dilation by radius $r$, and Gaussian smoothing at scale $s$ yield hard support $M_h$ and soft support $m_r$, with $B$ its boundary ring of width $w$. The core $C$, release region $R$, and exterior $O$ are
	\begin{equation}
		\begin{aligned}
			C&=M_h\odot(1-B),\qquad R=\max(M_h,B),\\
			O&=1-m_r.
		\end{aligned}\label{eq:driftrect-regions}
	\end{equation}
	These weights respectively focus changed-token guidance, release motion across the edit boundary, and protect source-stable content. The supports overlap: $C$ lies within $R$, and soft exterior weights may coexist with release weights. The fixed mask pipeline includes its original resizing and projection operations; no target image or ground-truth evaluation mask is used.
	
	\begin{figure}[t]
		\centering
		\includegraphics[width=.99\linewidth,keepaspectratio]{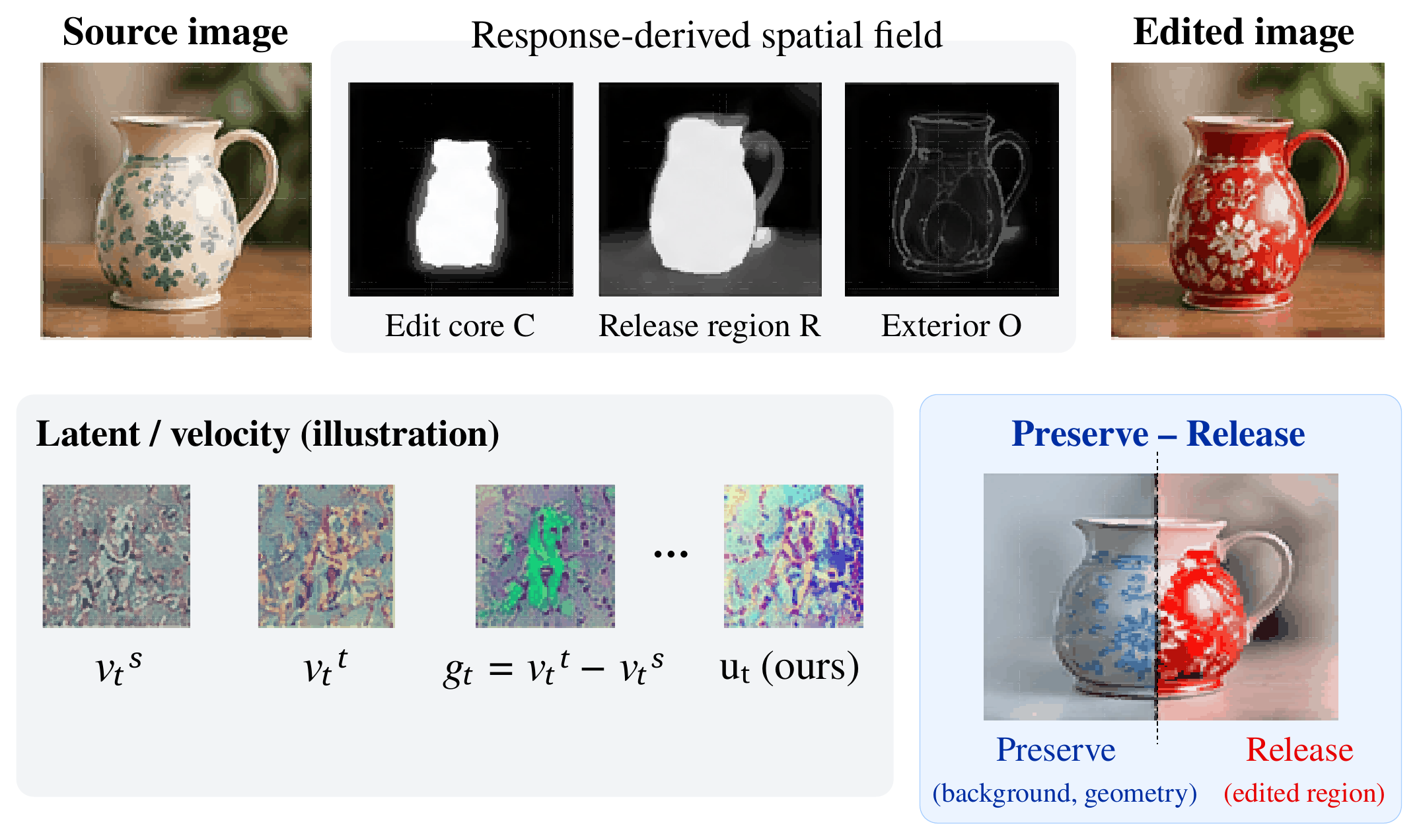}
		\caption{Response-guided spatial field: edit core, release region, and protected exterior.}
		\label{fig:spatial-guidance-main}
	\end{figure}
	
	\subsection{Exterior Trajectory Stabilization}
	\label{subsec:driftrect_stability}
	Exterior damping suppresses new collateral motion, while an aligned source reference supplies a bounded direction for correcting accumulated displacement.
	
	\paragraph{Late exterior damping.}
	We attenuate the native drive in protected regions after onset $\tau_d$:
	\begin{equation}
		\bm\delta_i^{\mathrm{damp}}=-\kappa_iO\odot\mathbf g_i,
		\qquad\kappa_i=\kappa\,d(i;\tau_d).\label{eq:damp}
	\end{equation}
	Here $\kappa$ bounds damping and the fixed schedule $d$ vanishes before $\tau_d$, then increases. This leaves early target-conditioned motion comparatively unconstrained. Since $O=1-m_r$, damping decreases toward prompt-responsive areas, so preserving the exterior does not uniformly suppress the motion needed for the requested edit.
	
	\paragraph{Inversion-referenced source pullback.}
	At the selected step $i=\tau_a$ ($h_i<0$), we predict one source-conditioned step \emph{from the current edit state}, compare it with the aligned source reference, and project away an opposing component:
	\begin{align}
		\mathbf p_i&=\mathbf z_i+h_i\mathbf v_\theta(\mathbf z_i,t_i,c_s),\label{eq:driftrect-source-pred}\\
		\mathbf d_i&=O\odot(\bar{\mathbf z}_{i+1}^s-\mathbf p_i)/h_i,
		\quad\mathbf a_i=O\odot\mathbf g_i,\label{eq:driftrect-source-disp}\\
		\alpha_i&=\min\!\left(0,\frac{\langle\mathbf d_i,\mathbf a_i\rangle}{\|\mathbf a_i\|_2^2+\varepsilon}\right),\label{eq:driftrect-source-proj}\\
		\mathbf q_i&=O\odot(\mathbf d_i-\alpha_i\mathbf a_i).\label{eq:driftrect-source-safe}
	\end{align}
	Dividing the aligned reference-state discrepancy by $h_i$ converts it to a velocity correction. The initial discrepancy and the projected result each receive an exterior weight $O$, matching the frozen implementation. The pre-clipped correction satisfies $\langle\mathbf q_i,\mathbf g_i\rangle=\langle\mathbf d_i,\mathbf a_i\rangle-\alpha_i\|\mathbf a_i\|_2^2$. This inner product is nonnegative for $\varepsilon=0$ and $\|\mathbf a_i\|_2>0$, with a stabilizer-dependent residual otherwise, and the property is local rather than a full-trajectory guarantee. Defining $\operatorname{clip}_{\ell}(\mathbf y)=\mathbf y\min(1,\ell/(\|\mathbf y\|_2+\varepsilon))$, the single-step correction is
	\begin{equation}
		\bm\delta_i^{\mathrm{src}}=
		\begin{cases}
			\operatorname{clip}_{\eta_a\|\mathbf g_i\|_2}(\mathbf q_i),&i=\tau_a,\\
			\mathbf 0,&i\ne\tau_a.
		\end{cases}\label{eq:source-anchor}
	\end{equation}
	The inversion reference consequently provides a norm-bounded exterior cue without replacing the native edit trajectory.
	
	\subsection{Selective Edit Release}
	\label{subsec:driftrect_edit}
	\paragraph{Inversion-conditioned channel--time release.}
	Different latent channels may require different freedom within the edit support. For inversion endpoint $\mathbf z_{\mathrm{inv}}$ and channel $c$, define
	\begin{align}
		q_c&=\frac{|\mu(\mathbf z_{{\mathrm{inv}},c})-\mu(\mathbf x_c)|}
		{\operatorname{std}(\mathbf z_{{\mathrm{inv}},c})+\operatorname{std}(\mathbf x_c)+\varepsilon},\label{eq:driftrect-channel-score}\\
		G_c&=\operatorname{sigmoid}\!\left(\frac{r_c-\beta}{\lambda}\right),\label{eq:channels}
	\end{align}
	where $\pi=\operatorname{argsort}_{\uparrow}(q)$ and $r_{\pi(k)}=k/(n_c-1)$ denote the normalized ascending channel ranks ($n_c$ channels), and $\lambda>0$. Larger source--endpoint discrepancies therefore receive larger gates, with gating based on their ranks rather than raw discrepancy magnitudes. Together, a decaying time gate $s_i$ and $G_c$ set $\rho^{\mathrm{eff}}_{i,c}=1-G_c s_i(1-\rho_i)$ inside $R$, where $\rho_i$ is the frozen base correlation. The correlated-noise mixer modifies the target-side shifted state within $R$, leaving the native source branch and its sampled noise fixed. Re-evaluating the target velocity at this candidate state gives $\widetilde{\mathbf v}_i^t$ and
	\begin{equation}
		\bm\delta_i^{\mathrm{rel}}=\eta_r R\odot
		(\widetilde{\mathbf g}_i-\mathbf g_i),\quad
		\widetilde{\mathbf g}_i=\widetilde{\mathbf v}_i^t-\mathbf v_i^s.\label{eq:release}
	\end{equation}
	Here $\mathbf v_i^s=\mathbf v_\theta(\mathbf z_i^s,t_i,c_s)$ remains the native source response. Pointwise, the native drive plus this residual is $(1-\eta_rR)\mathbf g_i+\eta_rR\widetilde{\mathbf g}_i$: release interpolates toward the candidate target response inside its spatial support, not toward the source-reconstruction trajectory. Its contribution vanishes outside $R$, although exterior corrections may still act there. The coefficient and spatial support control release mixing but do not impose the global relative-norm cap used for source pullback and token compensation.
	
	\paragraph{Changed-token compensation.}
	We use longest-common-subsequence alignment of source and target prompts to identify changed target tokens, then boost their target embeddings by a fixed factor $b_{\mathrm{tok}}$. Let $\mathbf b_i^{\mathrm{tok}}$ be the resulting target-velocity difference from the native target response. The edit-core correction is
	\begin{equation}
		\bm\delta_i^{\mathrm{tok}}=
		\operatorname{clip}_{\eta_t\|\mathbf g_i\|_2}
		(C\odot\mathbf b_i^{\mathrm{tok}}).\label{eq:driftrect-token}
	\end{equation}
	Release adjusts local editability, while changed-token compensation reinforces the requested semantic change. Together with exterior stabilization, both act along the same native-driven trajectory; the online controller adds no trainable parameters.
	
	\begin{figure}[t]
		\centering
		\includegraphics[width=.99\linewidth,keepaspectratio]{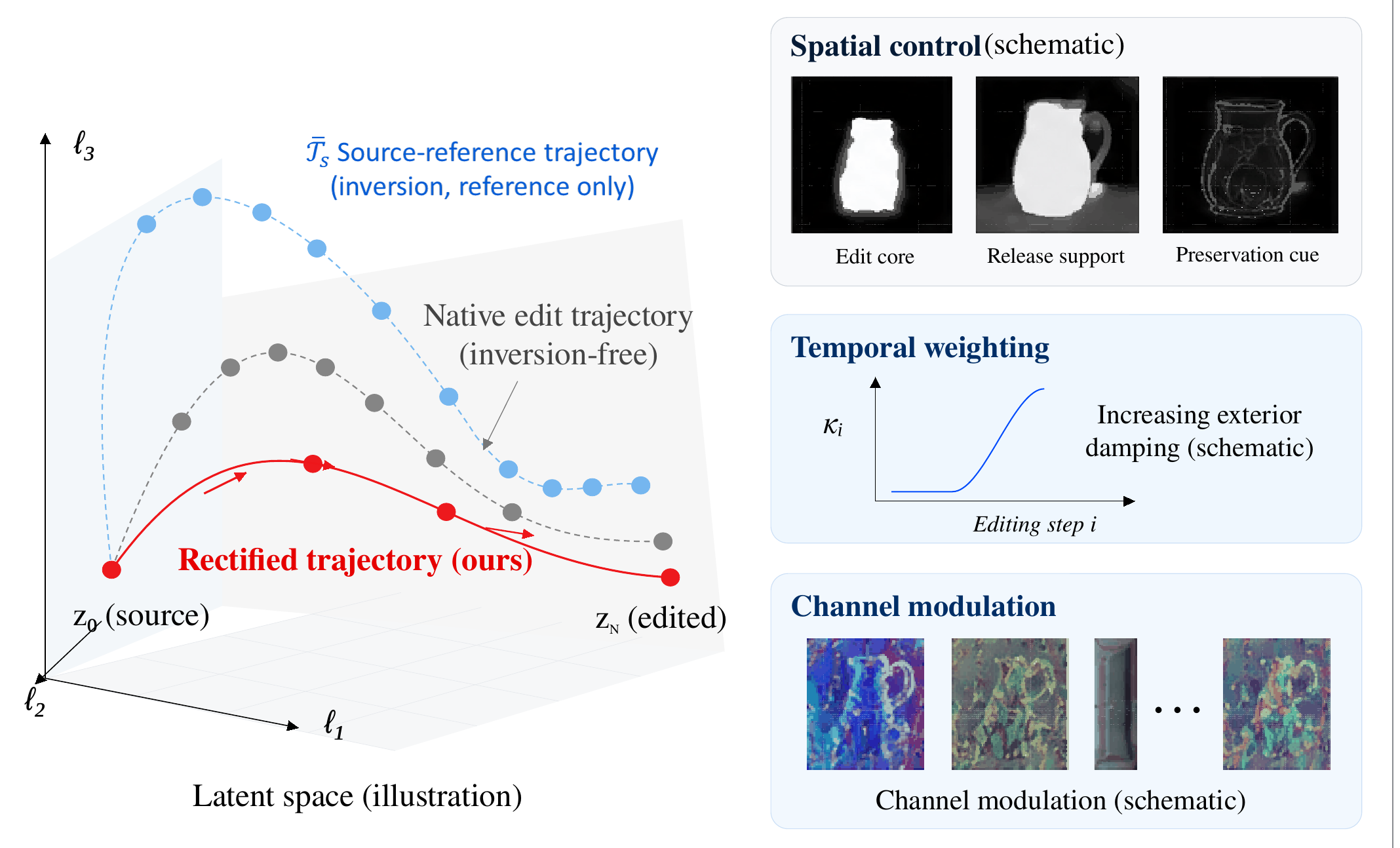}
		\caption{Native editing under spatial preserve--release control, with inversion as an auxiliary reference. Panels are schematic, not weight maps. States run from $\mathbf z_0=\mathbf x$ to $\mathbf z_N$ (Eq.~\eqref{eq:update}).}
		\label{fig:trajectory-guidance-main}
	\end{figure}
	
	\subsection{Block-wise Weight Reuse}
	\label{sec:sourcefour}
	The full controller evaluates the source, target, release, and changed-token paths per active step, with one additional source-anchor query. With streamed transformer weights, we use Full Serial (\serial{}) as the reference schedule, which separately traverses blocks for the source and already-shared target-side paths. \bwr{} instead executes all four independent batch-one paths while each block's weights remain resident on the GPU. For transformer block map $\mathcal B_j$ with parameters $W_j$ and path $k$, this is
	\begin{equation}
		H_j^{(k)}=\mathcal B_j(H_{j-1}^{(k)},\xi_i^{(k)};W_j),\quad
		k\in\{\mathrm{src},\mathrm{tgt},\mathrm{rel},\mathrm{tok}\}.\label{eq:driftrect-blocks}
	\end{equation}
	The schedule shares parameter residency, not batch arithmetic: normalization, attention, BF16 rounding, guidance, and stochastic samples remain path-specific. With $n$ active steps, repeated weight onloads fall from $2n+1$ to $n+1$ per streamed block, while both executions retain $4n+1$ sample-equivalent evaluations and the same solver updates and source-reference preparation. Exact output identity is checked on step-level tensors, final latents, and decoded images under the evaluated BF16 execution setting.
	
	\section{Experiments}
	\label{sec:experiments}
	\subsection{Experimental Setup}
	The \flowedit{}/\method{} protocol uses frozen FLUX.1-dev~\cite{flux2024}, 28 solver steps with 24 active editing steps, and source/target guidance 1.5/5.5, while external methods follow their audited configurations. Controlled28 contains 28 synthetic source--target pairs, while PIE-Bench provides 700 edit requests from 692 source images across ten categories~\cite{ju2024pnp}. Table~\ref{tab:pie700} reports seed~0 across methods, while paired \flowedit{}--\method{} preservation analyses use both seeds. CLIP-T~\cite{radford2021clip} and DINO-B/8~\cite{caron2021dino} use their original evaluation resolutions, while LPIPS-I~\cite{zhang2018lpips}, BG-LPIPS, and Boundary-MSE follow the frozen RGB256 evaluator. A frozen blinded Qwen3-VL-8B model~\cite{bai2025qwen3vl} evaluates task facts and preservation jointly. DINO-I measures source-image feature similarity (higher is better), whereas DINO-B/8 measures source-feature distance (lower is better). Additional implementation details, evaluation protocols, and experimental configurations are provided in the supplementary material.
	\begin{table*}[t]
		\centering\footnotesize
		\caption{PIE-Bench seed-0 comparison across 700 edit requests. \textbf{Bold} and \underline{underline} mark the best and second-best point estimates among the displayed methods. CLIP-T and DINO-B/8 use their frozen original-resolution evaluation, while the three preservation distances use RGB256.}
		\label{tab:pie700}
		\setlength{\tabcolsep}{5.2pt}
		\begin{tabular}{lccccc}\toprule
			Method & CLIP-T$\uparrow$ & DINO-B/8$\downarrow$ & LPIPS-I$\downarrow$ & BG-LPIPS$\downarrow$ & Boundary$\downarrow$\\\midrule
			\flowedit{} & 26.0588 & \underline{0.02524} & \underline{0.15827} & 0.07247 & \underline{0.01746}\\
			ReFlex & 26.0445 & 0.03153 & 0.18243 & \textbf{0.06015} & 0.02550\\
			RF-Edit & \textbf{26.5261} & 0.04199 & 0.26057 & 0.12507 & 0.02165\\
			RF-Inversion (ODE) & 25.4549 & 0.04232 & 0.25362 & 0.12999 & 0.02699\\
			FLUX-SDEdit & 24.2535 & 0.03412 & 0.20652 & 0.10667 & 0.01994\\
			\midrule
			\rowcolor{gray!9}\textbf{\method{}} & \underline{26.0631} & \textbf{0.02452} & \textbf{0.15434} & \underline{0.07044} & \textbf{0.01685}\\\bottomrule
		\end{tabular}
		\par\vspace{4pt}
		\noindent\parbox{.98\textwidth}{\scriptsize ReFlex generates at 1024 pixels; the other methods generate at 512. RF-Inversion uses its audited ODE configuration, and FLUX-SDEdit uses the fixed strength of 0.6. The two-seed comparison is limited to FlowEdit and full \method{}; no bold or underline denotes statistical significance.}
	\end{table*}

	\subsection{Comparative Evaluation}
	\paragraph{Controlled cross-method comparison.}
	The fixed Controlled28 pairs complement PIE-Bench by holding source/target prompts and sampled noise constant across editors. Table~\ref{tab:controlled} compares target alignment and source preservation under a fixed $0.95\times$ FlowEdit CLIP-T floor ($27.702$). Among the displayed methods satisfying this edit-alignment criterion, \method{} achieves the best DINO-I, LPIPS-I, and BG-LPIPS scores, demonstrating consistent preservation advantages. These results highlight the source-preservation advantage of selective trajectory rectification under a common edit-alignment requirement.

	\begin{table*}[t]
		\centering\footnotesize
		\caption{Controlled28 comparison (28 pairs; two seed records averaged within each pair). Bold and underline indicate the best and second-best point estimates among the displayed methods satisfying the fixed $0.95\times$ FlowEdit CLIP-T floor ($27.702$); $\times$ marks the others. This is a selected-method comparison.}
		\label{tab:controlled}
		\setlength{\tabcolsep}{5pt}
		\begin{tabular}{lccccc}\toprule
			Method & CLIP-T$\uparrow$ & DINO-I$\uparrow$ & LPIPS-I$\downarrow$ & BG-LPIPS$\downarrow$ & Boundary$\downarrow$\\\midrule
			RF-Inversion (ODE) & \textbf{29.686} & 0.514 & 0.365 & 0.152 & 0.0264\\
			\flowedit{} & \underline{29.160} & \underline{0.652} & \underline{0.252} & \underline{0.100} & 0.0225\\
			FLUX-SDEdit & 28.010 & 0.601 & 0.295 & 0.124 & \textbf{0.0198}\\
			\rowcolor{gray!9}\textbf{\method{}} & 29.035 & \textbf{0.664} & \textbf{0.239} & \textbf{0.095} & \underline{0.0210}\\\midrule
			\emph{RF-Edit}$^{\times}$ & \emph{23.104} & \emph{0.630} & \emph{0.212} & \emph{0.086} & \emph{0.0107}\\
			\emph{FireFlow}$^{\times}$ & \emph{24.323} & \emph{0.765} & \emph{0.137} & \emph{0.058} & \emph{0.0065}\\
			\emph{ReFlex}$^{\times}$ & \emph{26.715} & \emph{0.753} & \emph{0.202} & \emph{0.075} & \emph{0.0195}\\\bottomrule
		\end{tabular}
		\par
		\vspace{6pt}
		\noindent\parbox{.95\textwidth}{\scriptsize ReFlex uses archived BF16 block offloading and attention-head chunking (8 heads) at its native 1024-pixel resolution. CLIP-T uses ViT-B/32; DINO-I is the historical DINOv3 feature cosine similarity. Preservation metrics use RGB256. RF-Inversion uses its fixed ODE configuration, and FLUX-SDEdit retains its fixed official setting.}
	\end{table*}

	\paragraph{Source preservation and target alignment.}
	On Controlled28, \method{} reduces LPIPS-I, BG-LPIPS, and Boundary-MSE by 5.11\%, 4.51\%, and 6.73\% relative to \flowedit{}, respectively. These preservation gains are accompanied by a small paired CLIP-T difference of $-0.125$, with a 95\% confidence interval spanning zero. Local-attribute edits show a 6.95\% LPIPS-I reduction, compared with 3.19\% for background edits, highlighting the benefit of response-guided exterior control for localized changes.
	
\begin{figure}[t]
		\centering
		\includegraphics[width=.96\linewidth]{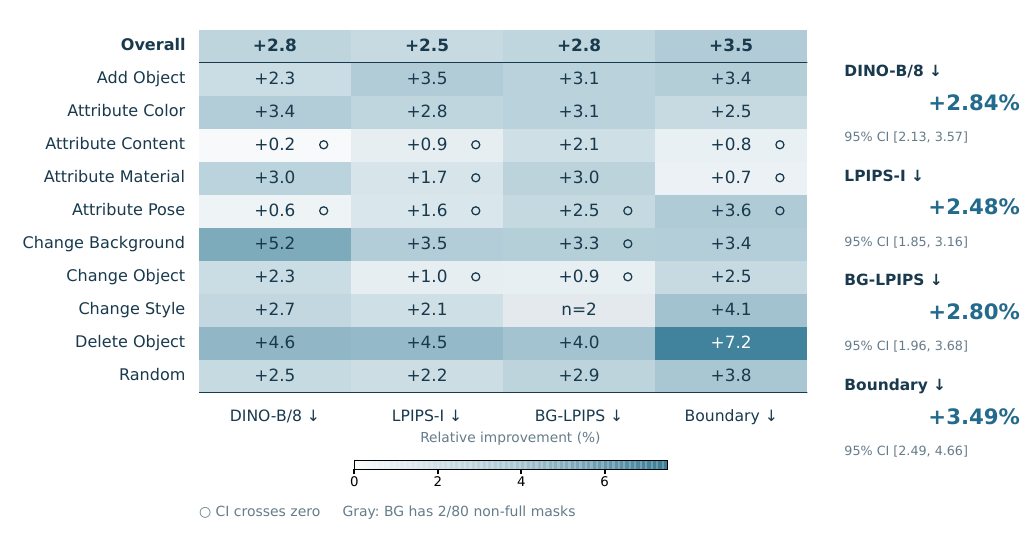}
		\caption{PIE-Bench seed-0 preservation gains by edit category across DINO-B/8, LPIPS-I, BG-LPIPS, and Boundary-MSE. The right panel reports overall paired effects and 95\% confidence intervals.}
		\label{fig:public-effects}
	\end{figure}

	Across both paired seeds on PIE-Bench, \method{} achieves reductions of \textbf{2.46\%} in LPIPS-I, \textbf{3.02\%} in BG-LPIPS, and \textbf{2.94\%} in boundary error. All three preserve the favorable direction under the frozen paired analyses. Category-level results are shown in Fig.~\ref{fig:public-effects}, and the independent 64-source study also improves full-image LPIPS-I and DINO distance by 3.36\% and 5.42\%. Taken together, these measurements support broader preservation than a gain confined to one perceptual metric or one controlled example.
	\paragraph{Cross-method comparison.}
	Table~\ref{tab:pie700} demonstrates a strong editing--preservation operating point for \method{} across the displayed methods. \method{} ranks first on DINO-B/8, LPIPS-I, and Boundary-MSE and second on CLIP-T and BG-LPIPS. It also improves all five displayed point estimates over native \flowedit{}. These results demonstrate that selective trajectory rectification improves source fidelity while maintaining competitive text alignment. The following component study further examines the mechanisms underlying these preservation gains.
	
	\paragraph{Automated completion and conditional preservation.}
	\label{sec:completion}
	We jointly assess task completion and source preservation using a frozen, blinded Qwen3-VL-8B evaluator on the two-seed PIE-Bench outputs. Each request specifies visually testable edit facts $f_j\in\{0,1\}$ and an unrelated-content preservation judgment $p\in\{0,1\}$. We define task completion $T$ and joint completion--preservation $J$ as
	\begin{equation}
		T=\prod_{j=1}^{m} f_j,\qquad J=T\,p.
		\label{eq:edit-assessment}
	\end{equation}
	The evaluator requires all requested facts to be satisfied and jointly assesses preservation of unrelated source content. We report these results as automated VLM-based assessments.
	
	\begin{table}[t]
		\centering\scriptsize
		\caption{PIE-Bench task completion assessed by the frozen blinded automated evaluator.}
		\label{tab:task-rates}
		\setlength{\tabcolsep}{2.1pt}
		\begin{tabular}{lrrr}\toprule
			Criterion & \flowedit{} & \method{} & $\Delta$ \\\midrule
			Task completion & 38.51\% & 38.66\% & $+0.14$ \\
			Task $+$ preservation & 37.50\% & 37.64\% & $+0.14$ \\\bottomrule
		\end{tabular}
	\end{table}
	
	Table~\ref{tab:task-rates} shows comparable automated task and joint completion rates. Among 1,400 matched request--seed outputs, 514 are judged completed by both methods; these pairs cover 302 requests and 299 distinct source images. Within this common subset, the three reported preservation distances favor \method{} (Table~\ref{tab:joint-complete}). Because these are paired outputs for the same requests, their comparison helps distinguish source preservation from merely avoiding the requested edit.
	\begin{table}[t]
		\centering\scriptsize
		\caption{Source preservation on 514 paired outputs jointly judged completed. Relative reductions are source-cluster weighted.}
		\label{tab:joint-complete}
		\setlength{\tabcolsep}{2.3pt}
		\begin{tabular}{lrrr}\toprule
			Metric $\downarrow$ & \flowedit{} & \method{} & Reduction\\\midrule
			LPIPS-I & .180405 & \textbf{.175464} & 2.74\%\\
			BG-LPIPS & .095521 & \textbf{.092167} & 3.51\%\\
			Boundary-MSE & .020843 & \textbf{.020213} & 3.02\%\\\bottomrule
		\end{tabular}
	\end{table}
	
	\paragraph{Qualitative preservation.} Figure~\ref{fig:qualitative} compares fixed synthetic sources under identical editing instructions. Changing an attribute may also alter unrelated object geometry. In the glass and chair examples of Fig.~\ref{fig:quality}, \method{} retains reflections and chair geometry more faithfully, consistent with response-guided exterior protection.
	
	Additional evaluation statistics, automated-assessment details, and qualitative comparisons are provided in the supplementary material.

	\subsection{Ablation and Execution Studies}
	\label{sec:controls}\label{sec:factor}
	\paragraph{What drives preservation?}
	The component results in Table~\ref{tab:component-main} identify spatial support and channel--time release as the principal contributors to source preservation. Removing spatial support increases LPIPS-I from .23896 to .24402, while removing channel--time release raises LPIPS-I to .24853 and BG-LPIPS from .09519 to .09845. These results highlight the importance of spatially selective protection and release in controlling editing trajectories. Changed-token compensation provides complementary semantic reinforcement, increasing CLIP-T from 28.9726 to 29.0347.
	
	\begin{table}[!htbp]
		\centering\footnotesize
		\caption{Controlled28 component ablation (28 pairs, two seeds). The spatial-support row sets the shared mask to one; other rows remove only the named correction.}
		\label{tab:component-main}
		\setlength{\tabcolsep}{2.2pt}
		\begin{tabularx}{\columnwidth}{@{}>{\raggedright\arraybackslash}Xrrrr@{}}\toprule
			Variant & CLIP-T$\uparrow$ & LPIPS-I$\downarrow$ & BG$\downarrow$ & Boundary$\downarrow$\\\midrule
			Native FlowEdit &29.1601&.25183&.09968&.02252\\
			w/o spatial support &29.2392&.24402&.09719&.02133\\
			w/o source pullback &29.0195&.23893&.09513&.02098\\
			w/o channel--time release &29.1043&.24853&.09845&.02238\\
			w/o token compensation &28.9726&.23803&.09485&.02119\\\midrule
			\rowcolor{gray!9}\textbf{\method{} (full)} &29.0347&.23896&.09519&.02100\\\bottomrule
		\end{tabularx}
	\end{table}
	
	\begin{figure*}[!t]
		\centering
		\includegraphics[width=.84\textwidth,keepaspectratio]{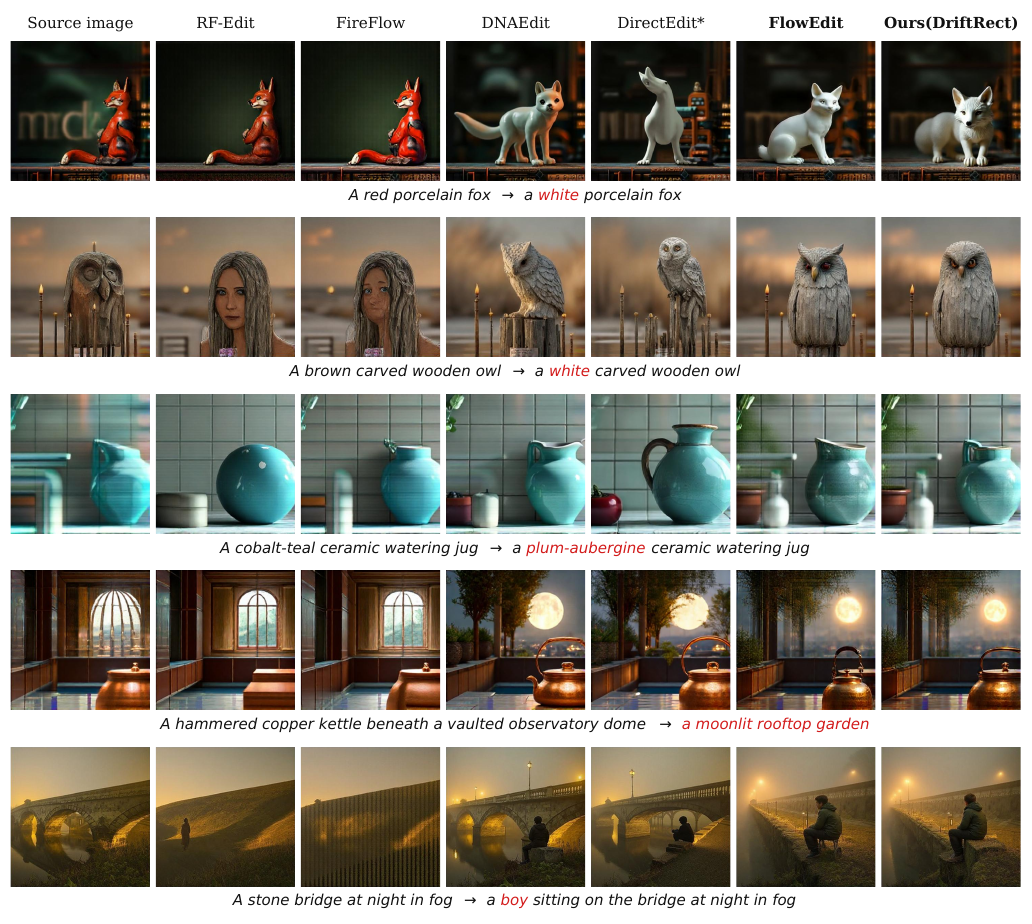}
		\caption{Controlled28 qualitative comparison (five seed-0 examples). Columns show synthetic sources and edits by RF-Edit, FireFlow, DNAEdit, DirectEdit, \flowedit{}, and \method{} under the same instructions.}
		\label{fig:qualitative}
	\end{figure*}
	\paragraph{Spatial allocation beyond the controlled set.}
	The frozen 64-source validation includes HumanEdit and Emu Edit instructions outside Controlled28. Relative to native FlowEdit, the full controller reduces LPIPS-I by 3.36\% and DINO distance by 5.42\%. On the 32 sources with valid evaluation masks, spatial damping yields lower BG-LPIPS than global velocity scaling matched to the post-correction norm (0.104879 versus 0.105319). This separate matched-norm comparison supports the role of spatial allocation rather than only reduced velocity magnitude. Together with the controlled removal of release and spatial support, it links source-detail retention to where and when the velocity field is corrected.

	\begin{figure*}[t]
		\centering
		\includegraphics[width=.84\textwidth,keepaspectratio]{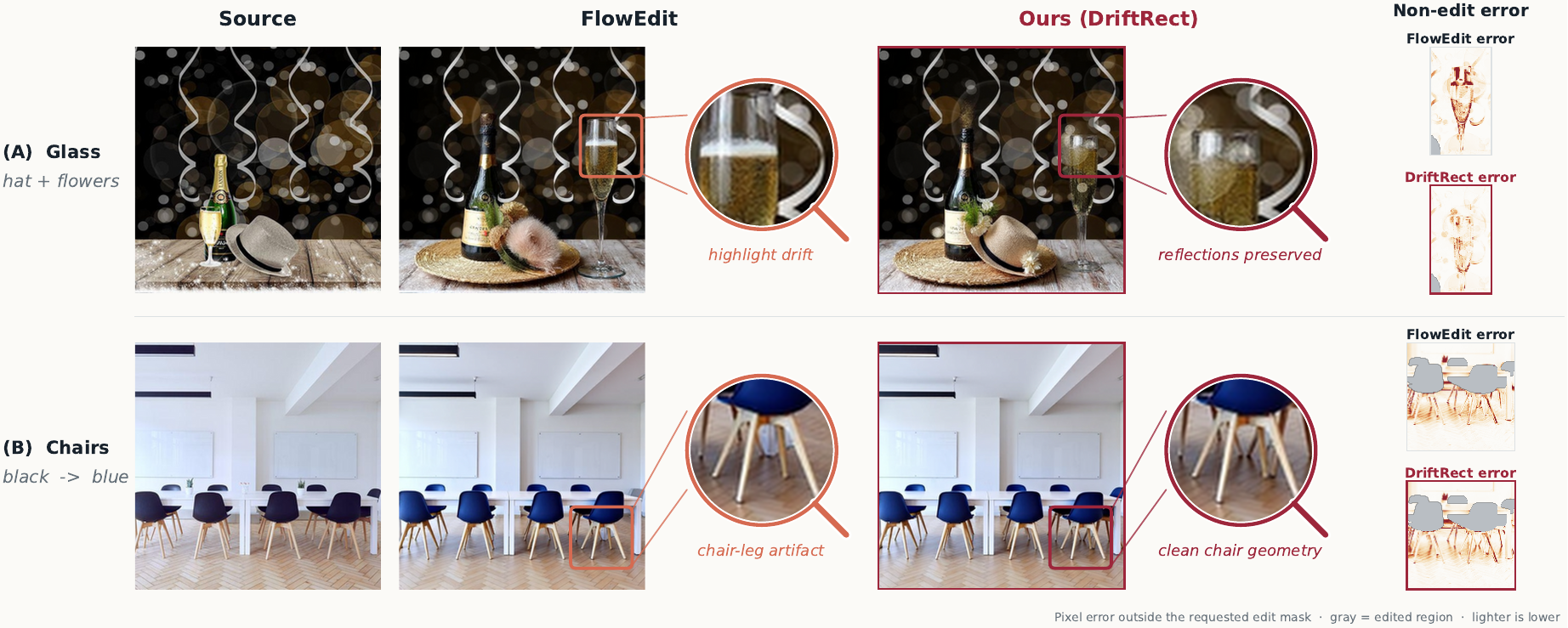}
		\caption{PIE-Bench local-detail comparisons. \flowedit{} alters glass reflections and chair geometry outside the edit support; \method{} better preserves source details, as shown by non-edit-region error maps.}
		\label{fig:quality}
	\end{figure*}
	\begin{figure*}[!t]
		\centering
		\includegraphics[width=.80\textwidth,keepaspectratio]{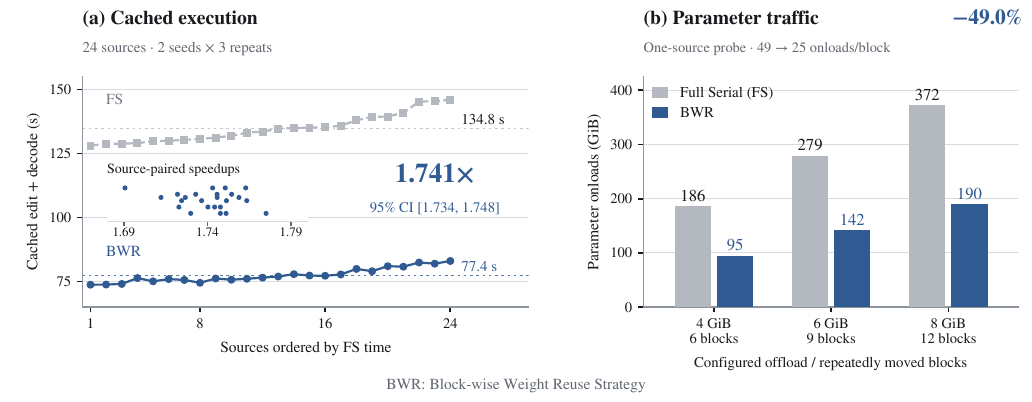}
		\caption{\bwr{} execution evidence. (a) Cached FS versus BWR latency on 24 sources: 1.741$\times$ same-controller speedup. (b) Independent 4/6/8-GiB probes: 48.94\% less transfer at 4 GiB. Both executions retain 97 evaluations and match tested BF16 outputs.}
		\label{fig:source4-main}
	\end{figure*}
	\paragraph{Role of source information.}
	The endpoint conditions release channels and one aligned state supports pullback. The online controller reads only these two source references.
	\paragraph{Exact execution and latency.}
	\label{sec:timing}
	Across 24 frozen sources, two seeds, and three repeats, methods alternate on the same RTX 4090 (432 jobs/144 triplets). Cached times include loading the input, editing, and BF16 decoding under 4-GiB weight streaming, but exclude model loading and reference preparation.

	Figure~\ref{fig:source4-main} shows 134.836~s (\serial{}) versus 77.444~s (\bwr{}), a 1.741$\times$ cached same-controller speedup. Weight reuse cuts onloads from 49 to 25 per block and 4-GiB traffic from 186.262 to 95.112 GiB (48.94\%). Both retain 97 sample-equivalent evaluations, with exact agreement on 144 final latents/PNGs and 62,208 intermediate fields.
	
	\paragraph{Weight reuse across memory budgets.}
	Independent weight-traffic measurements at 6 and 8~GiB confirm the same transfer-reduction pattern, decreasing traffic from 279/372~GiB (\serial{}) to 142/190~GiB (\bwr{}), respectively. With $n=24$ active editing steps, the observed onload reduction agrees with the predicted change from $2n+1$ to $n+1$ loads per streamed block. These measurements demonstrate consistent parameter-transfer savings while preserving the complete conditional-evaluation and solver schedule.
	
	\Needspace{4\baselineskip}
	\paragraph{Amortized execution across multiple instructions.}
	Reusing source preparation across multiple instructions provides an additional efficiency benefit. In the eight-source study, cumulative time across four requests decreases from 564.73~s with native \flowedit{} to 470.29~s with the full \method{} pipeline, a 16.72\% reduction. The cumulative advantage also appears at three requests (375.24 versus 423.55~s). Two-request totals are 282.72 versus 282.00~s, while first-use times including source preparation are 188.20 versus 140.35~s. Separately, the 1.741$\times$ BWR speedup measures cached execution of the same controller.

	\paragraph{Category-level preservation.}
	The complete paired PIE-Bench evaluation further demonstrates the consistency of \method{} across diverse editing tasks. After averaging the two seeds within each request, the mean effects favor \method{} on LPIPS-I, BG-LPIPS, and boundary error across all ten official edit categories, covering object, attribute, and background modifications. The qualitative comparisons in Figs.~\ref{fig:qualitative} and~\ref{fig:quality} illustrate the same preservation behavior at the level of individual details. The response-derived supports come from source- and target-conditioned responses at a shared latent state, without requiring a target image or an annotated edit mask at inference time. This allows the same controller to act on object changes, local attributes, and background edits while keeping the original FlowEdit update as the semantic drive.

	Additional component analyses, category-level results, and execution details are provided in the supplementary material.
	
	\section{Conclusion}
	\label{sec:discussion}
	This paper introduces \method{}, a selective trajectory rectification framework combining direct editing with auxiliary source-inversion references. It retains the native editing drive and coordinates exterior stabilization, local release, and semantic reinforcement to preserve source content while enabling target edits. Experiments on Controlled28 and PIE-Bench show gains in perceptual fidelity, background preservation, and boundary consistency, including among edits jointly judged complete by a frozen evaluator. \bwr{} reduces parameter transfers, accelerating cached execution of the same 97-evaluation controller by $1.741\times$ under tested weight streaming while preserving BF16 outputs. These results demonstrate the value of selective rectification for balancing editability, preservation, and efficiency.
	\section*{LLM Usage Statement}
	OpenAI ChatGPT and Codex were used to assist with manuscript revision, language refinement, literature organization, LaTeX preparation, code development, experimental analysis, and figure preparation. All scientific decisions, experimental results, and manuscript content were reviewed and verified by the human authors, who take full responsibility for the submitted work.
	
	{\small
		\bibliographystyle{ieeenat_fullname}
		\bibliography{references}
	}
\end{document}